\documentclass{article}

\usepackage[preprint]{neurips_2026}

\usepackage[utf8]{inputenc} 
\usepackage[T1]{fontenc}    
\usepackage{hyperref}       
\usepackage{url}            
\usepackage{booktabs}       
\usepackage{amsfonts}       
\usepackage{nicefrac}       
\usepackage{microtype}      
\usepackage{xcolor}         

\usepackage{amssymb}
\usepackage{graphicx}
\usepackage{subcaption}
\usepackage{pifont}
\usepackage{mathtools}
\usepackage[capitalize]{cleveref} 
\crefname{equation}{Eq.}{Eqs.}
\Crefname{equation}{Eq.}{Eqs.}
\usepackage{forest}
\usetikzlibrary{svg.path}

\newcommand{\cmark}{\textcolor{green!55!black}{\ding{51}}}
\newcommand{\xmark}{\textcolor{red!80!black}{\ding{55}}}
\newcommand{\pmark}{\textcolor{blue!80!black}{$\triangle$}}  

\makeatletter
\g@addto@macro\UrlBreaks{\do\-\do\_\do\=\do\&}
\makeatother
\newcommand{\calX}{\mathcal{X}}
\newcommand{\calN}{\mathcal{N}}
\newcommand{\calP}{\mathcal{P}}
\newcommand{\calD}{\mathcal{D}}
\newcommand{\varf}{\sigma^{2}_{f}}
\newcommand{\varn}{\sigma^{2}_{\epsilon}}
\newcommand{\veczero}{\boldsymbol{0}}
\newcommand{\vecf}{\boldsymbol{f}}
\newcommand{\vecg}{\boldsymbol{g}}
\newcommand{\vecb}{\boldsymbol{b}}
\newcommand{\vecx}{\boldsymbol{x}}
\newcommand{\vecy}{\boldsymbol{y}}
\newcommand{\vecz}{\boldsymbol{z}}
\newcommand{\vecr}{\boldsymbol{r}}
\newcommand{\vecc}{\boldsymbol{c}}
\newcommand{\veceta}{\boldsymbol{\eta}}
\newcommand{\vecell}{\boldsymbol{\ell}}
\newcommand{\matSigma}{\Sigma}
\newcommand{\relu}{\texttt{relu}}
\newcommand{\vecmu}{\boldsymbol{\mu}}
\newcommand{\vectheta}{\boldsymbol{\theta}}
\newcommand{\argmin}{\mathop{\mathrm{argmin}}}
\newcommand{\floor}[1]{\lfloor #1 \rfloor}
\newcommand{\smashsmall}[1]{\smash{\small #1}}

\renewcommand{\paragraph}[1]{\vspace{0.3em}\noindent\textbf{#1}\hspace{0.3em}}

\title{Optuna GPSampler: Fast yet High-Performing Gaussian Process-Based Bayesian Optimization}

\author{%
  Shuhei Watanabe\thanks{Equal contribution.} \\
  Independent Researcher\thanks{The software was developed while the author was affiliated with Preferred Networks, Inc.} \\
  \texttt{shuhei.watanabe.utokyo@gmail.com} \\
  \And
  Kaito Baba\textsuperscript{$\ast$}\quad\qquad Eri Sawada \\
  The University of Tokyo\thanks{The software was developed at Preferred Networks, Inc.}\\
  Preferred Networks, Inc. \\
  \texttt{baba-kaito662@g.ecc.u-tokyo.ac.jp}\\[-3mm]
  \And
  Yunzhuo Wang\qquad Yoshihiko Ozaki\qquad Masashi Shibata \\
  Preferred Networks, Inc. \\[-3mm]
}

\begin{document}

\maketitle

\begingroup
  \small\sffamily\color{blue!50!black}
  \tikzset{resource icon/.style={
    x=1pt, y=1pt, baseline=0pt, line width=0.65pt,
    line cap=round, line join=round
  }}
  \centerline{%
    \href{https://github.com/optuna/optuna}{%
%
%
%
%
\tikz[baseline={([yshift=0.7pt]current bounding box.south)}]{%
  \fill[black] svg[xscale=0.55, yscale=-0.55] {
    M6.766 11.328c-2.063-.25-3.516-1.734-3.516-3.656
    0-.781.281-1.625.75-2.188-.203-.515-.172-1.609.063-2.062
    .625-.078 1.468.25 1.968.703.594-.187 1.219-.281 1.985-.281
    .765 0 1.39.094 1.953.265.484-.437 1.344-.765 1.969-.687
    .218.422.25 1.515.046 2.047.5.593.766 1.39.766 2.203
    0 1.922-1.453 3.375-3.547 3.64.531.344.89 1.094.89 1.954
    v1.625c0 .468.391.734.86.547C13.781 14.359 16 11.53 16 8.03
    16 3.61 12.406 0 7.984 0 3.563 0 0 3.61 0 8.031
    a7.88 7.88 0 0 0 5.172 7.422c.422.156.828-.125.828-.547
    v-1.25c-.219.094-.5.156-.75.156-1.031 0-1.64-.562-2.078-1.609
    -.172-.422-.36-.672-.719-.719-.187-.015-.25-.093-.25-.187
    0-.188.313-.328.625-.328.453 0 .844.281 1.25.86
    .313.452.64.655 1.031.655s.641-.14 1-.5c.266-.265.47-.5.657-.656
  };
}%
      \enspace Optuna GitHub}%
    \qquad
    \href{https://optuna.readthedocs.io/en/stable/reference/samplers/generated/optuna.samplers.GPSampler.html}{%
      \tikz[resource icon]{\draw (5,0) to[bend right=16] (0,1) -- (0,7)
        to[bend left=16] (5,6) to[bend left=16] (10,7) -- (10,1)
        to[bend right=16] (5,0) -- (5,6);}%
      \enspace GPSampler Docs}%
  }
  \vspace{3pt}
  \color{black}
  \centerline{%
    \begin{tabular}{@{}r@{\ }l@{}}
      Installation: & \texttt{pip install optuna scipy torch} \\
      API: & \texttt{optuna.samplers.GPSampler}
    \end{tabular}%
  }
\endgroup
\vspace{3mm}

\begin{abstract}
  Gaussian process-based Bayesian optimization (GPBO) is a widely used approach to expensive black-box optimization (BBO).
  Although Optuna is broadly adopted for BBO, its native BO functionality has historically centered on the tree-structured Parzen estimator.
  We introduce \texttt{GPSampler}, a GPBO sampler stable since Optuna 5.0 that supports single- and multi-objective optimization, outcome constraints, and batch suggestion.
  \texttt{GPSampler} follows a convention-over-configuration (CoC) design where Optuna provides a fixed GPBO pipeline while OptunaHub offers configurable alternatives.
  This design eliminates dependencies on GP and GPBO frameworks, enabling implementation-level optimization tailored to the fixed pipeline and keeping Optuna's maintenance surface small.
  Experiments on representative problems show 10--100$\times$ speedups over a conventional GPBO pipeline while retaining competitive performance under their respective default configurations.
\end{abstract}

\setcounter{footnote}{0}
\section{Introduction}

Gaussian process-based Bayesian optimization (GPBO)~\citep{snoek2012practical} is a well-established approach to expensive black-box optimization (BBO)~\citep{turner2021bayesian,cowen2022hebo}.
It has been applied in various areas, including materials science~\citep{xue2016accelerated,kotthoff2021bayesian} and hyperparameter optimization (HPO)~\citep{feurer2019hyperparameter,bischl2023hyperparameter}.
As these applications have matured, a rich ecosystem of GPBO libraries has emerged, such as SMAC3~\citep{lindauer2022smac3}, Spearmint~\citep{snoek2012practical}, GPyOpt~\citep{gpyopt2016}, and Ax~\citep{olson2025ax}, which builds on BoTorch~\citep{balandat2020botorch}.\footnote{
  Since Ax and BoTorch are developed as sister projects, we refer to the combined Ax-BoTorch stack as \emph{BoTorch} for brevity.
}

Optuna~\citep{akiba2019optuna} is widely used for BBO and is best known for its implementation of the tree-structured Parzen estimator (TPE)~\citep{bergstra2011algorithms,watanabe2023tree}.
GPBO has historically been available in Optuna through \texttt{BoTorchSampler}, an integration with the BoTorch library.
BoTorch provides a flexible and extensible framework for constructing GPBO pipelines, including configurable surrogate models and acquisition functions (AFs) as well as GPU acceleration.
Although \texttt{BoTorchSampler} provides sensible defaults, it retains the full BoTorch dependencies and customization of \texttt{BoTorchSampler} generally requires implementing BoTorch-level routines rather than configuring individual GPBO components through an Optuna-native interface.
Consequently, using a general-purpose GPBO stack introduces dependencies and implementation overhead unnecessary for many common Optuna workloads.
\vspace{-1mm}

This observation motivated the introduction of \texttt{GPSampler}, Optuna's native GPBO sampler, following a convention-over-configuration (CoC) design.
Rather than requiring users to assemble a pipeline from configurable GPBO components, \texttt{optuna.samplers.GPSampler} provides a single tuned pipeline with a selected set of kernels, AFs, and optimization procedures.
Its implementation uses PyTorch's automatic differentiation~\citep{paszke2019pytorch} together with SciPy's optimizers~\citep{virtanen2020scipy} rather than GPyTorch~\citep{gardner2018gpytorch}.
This keeps \texttt{GPSampler} free of the GP- and GPBO-specific framework layers and easy to maintain.

\vspace{-1mm}
\texttt{GPSampler} was first released experimentally in Optuna 3.6 with support for single-objective optimization~\citep{watanabe2024gpsampler}.
Since then, it has been extended to support multi-objective optimization, outcome constraints~\citep{baba2025gpsamplerconstraint,baba2025gpsamplerconstraintmultiobjective}, and batch suggestion~\citep{sawada2026gpsamplerparallel}.
Its internal architecture has also been refactored to facilitate the integration of the supported AFs without altering the public interface.
These developments culminated in the stabilization of \texttt{GPSampler} in Optuna 5.0.
By keeping its GPBO pipeline fixed, \texttt{GPSampler} remains a compact, well-tested native implementation covering common optimization settings while limiting dependencies and Optuna's maintenance surface.
In addition, our pipeline-specific optimization enables major runtime improvements.
\texttt{GPSampler} is thus intended as the default choice for GPBO in Optuna, with OptunaHub~\citep{ozaki2025optunahub} providing framework-level configurability through alternatives such as \texttt{BoTorchSampler}.

\vspace{-1mm}
This paper describes the design and implementation of \texttt{GPSampler}, including its fixed GPBO pipeline, supported capabilities, and implementation choices.
We evaluate its optimization performance and computational runtime relative to \texttt{BoTorchSampler} under their default configurations.
Our results show that \texttt{GPSampler} substantially reduces runtime while maintaining competitive optimization performance.
We conclude by discussing its current limitations and broader impacts.
The contribution of this paper is not a new GPBO methodology but the design, computationally efficient implementation, and evaluation of a compact native GPBO pipeline for a wide range of optimization settings.
We describe the design as of Optuna 5.0.
For later updates, we refer the reader to \Cref{appx:sec:updates-since-optuna-5}.

\vspace{-1mm}
\section{Background \& related work}

\vspace{-1mm}
This section reviews design trade-offs of existing GPBO libraries to clarify the \texttt{GPSampler}'s position.

\vspace{-1mm}
\subsection{Problem settings}

\vspace{-1mm}
We consider BBO over a search space $\calX \subseteq \mathbb{R}^D$ with expensive, noisy point evaluations of the objectives and no access to gradients.
Let $f\colon\calX\to\mathbb{R}^M$ denote the (vector-valued) objective function observed at each trial, optionally alongside outcome constraints $g\colon\calX\to\mathbb{R}^L$ that define the feasible region $\Omega \coloneqq \{\vecx \in \calX \mid g(\vecx) \preceq \veczero_L\}$.
Here, $\vecy \preceq \vecy^\prime$ denotes the element-wise inequality, and $\vecy \prec \vecy^\prime$ denotes Pareto dominance, i.e., $\vecy \preceq \vecy^\prime$ and $\vecy \neq \vecy^\prime$.
For $M=1$, we seek $\vecx^\star \in \argmin_{\vecx \in \Omega} f(\vecx)$.
For $M>1$ conflicting objectives, no single $\vecx \in \Omega$ generally minimizes every objective simultaneously, so multi-objective BO seeks to approximate the Pareto set \smashsmall{$\{\vecx \in \Omega \mid \nexists \vecx^\prime \in \Omega ~\mathrm{s.t.}~ f(\vecx^\prime)\prec f(\vecx)\}$}.

BO proceeds by iteratively fitting a GP surrogate to the trial history $\calD_N = \smash{\{(\vecx_n, \vecy_n, \vecc_n)\}_{n=1}^N}$, where $\vecy_n = f(\vecx_n) + \epsilon_y$ and $\vecc_n = g(\vecx_n) + \epsilon_c$ are noisy observations, and maximizing an AF $\alpha(\vecx \mid \calD_N)$ to obtain the next candidate.
For concurrent evaluations, a set of $Q$ candidates $\smash[t]{\vecx^{(1:Q)}} \coloneqq \smash[t]{[\vecx^{(1)}, \ldots, \vecx^{(Q)}]}$ must be suggested together.
A \emph{$q$-batch} AF $\alpha(\smash[t]{\vecx^{(1:Q)}} \mid \calD_N)\colon\calX^Q \rightarrow \mathbb{R}$ promotes diversity in batch suggestions.
BoTorch and Optuna \texttt{GPSampler} maximize the AF by multi-start optimization.
Batching AF calls (\emph{$t$-batching}) accelerates multi-start optimization~\citep{irie2025batch}.
\texttt{GPSampler} exposes $q$-batch suggestion and uses $t$-batching internally for AF optimization.

\begin{table}[t]
  \begin{center}
    \caption{
      Comparison of major libraries. ``Conf.''\ indicates whether the surrogate and AF are configurable. ``MO'' and ``C'' stand for multi-objective and constrained optimization, respectively. \pmark~denotes partial support. In ``Conf.'', it indicates users cannot customize AFs and choose from predefined AFs. Dependencies are qualitatively rated based on portability and complexity.
    }
    \label{tab:library-comparison}
    \makebox[0.96\textwidth][c]{
      \resizebox{0.96\textwidth}{!}{
        \begin{tabular}{llcccc}
          \toprule
          Library & Surrogate's Dependency Footprint & Conf. & MO & C & $q$-Batch \\
          \midrule
          Optuna 5.0 & \pmark~PyTorch & \xmark & \cmark & \cmark & \cmark \\
          BayesianOptimization & \cmark~scikit-learn & \pmark & \xmark & \cmark & \pmark\textsuperscript{a} \\
          SMAC3 & \cmark~scikit-learn & \pmark & \cmark\textsuperscript{b} & \xmark & \xmark \\
          BoFire & \xmark~GPyTorch (via BoTorch) & \pmark & \cmark & \cmark & \cmark \\
          BoTorch (Ax) & \xmark~GPyTorch & \cmark & \cmark & \cmark & \cmark \\
          Trieste & \xmark~GPflow / TensorFlow & \cmark & \cmark & \cmark & \cmark \\
          \bottomrule
          \multicolumn{6}{@{}l}{\footnotesize $^{a}$ Constant liar~\citep{ginsbourger2010kriging} is supported instead of exact $q$-batch-based AFs.} \\
          \multicolumn{6}{@{}l}{\footnotesize $^{b}$ Multi-objective support is via ParEGO-based scalarization only.} \\
        \end{tabular}
      }
    }
  \end{center}
  \vspace{-7mm}
\end{table}

\vspace{-1mm}
\subsection{GPBO libraries}

\vspace{-1mm}
Beyond BoTorch/Ax, SMAC3~\citep{lindauer2022smac3}, BayesianOptimization~\citep{nogueira2014bayesopt}, Trieste~\citep{trieste2023}, and BoFire~\citep{durholt2024bofire} are actively maintained and support GPBO.
They differ mainly in their surrogate backends and how much of each backend they expose to users.
BoFire builds on BoTorch for experimental design with domain-specific constraints such as mixture constraints.
Trieste plays a role analogous to BoTorch on GPflow/TensorFlow.
Its modular research-oriented framework supports batch, multi-objective, constrained, and multi-fidelity BO.
BayesianOptimization wraps a scikit-learn GP with a few AFs, leaving multi-objective and batch suggestion out of scope.
SMAC3 primarily uses random-forest-based BO.
Its GPBO path supports a few single-objective AFs on log-transformed objectives~\citep{watanabe2024derivation} and ParEGO~\citep{knowles2006parego} for multiple objectives.
GPyOpt~\citep{gpyopt2016}, Spearmint~\citep{snoek2012practical}, scikit-optimize~\citep{skopt}, and HEBO~\citep{cowen2022hebo} are no longer actively maintained, and Hyperopt~\citep{bergstra2015hyperopt} dropped GP support in favor of TPE.

\vspace{-1mm}
Among GPBO-centered libraries, configurability and dependencies create a trade-off (\Cref{tab:library-comparison}).
BoTorch and Trieste sit at the configurable end, exposing the surrogate and AF at the cost of heavy dependencies.
BoFire fixes the experimental design pipeline, limiting BoTorch's configurability.
BayesianOptimization is lighter but lacks multi-objective and batch support.
\texttt{GPSampler} targets the middle ground---a fixed GP and AF with light dependencies that still covers multi-objective, constrained, and batch settings.
For framework-level configurability, \texttt{BoTorchSampler} remains available via OptunaHub~\citep{ozaki2025optunahub}.

\vspace{-1mm}
\section{Design choices for the GPBO pipeline}
\label{sec:design-choices}
\vspace{-1mm}
This section describes our design choices for the GP regressor, AFs, and AF optimization.
We defer the technical details of each component to \Cref{appx:sec:gpbo-basics} and list the track record of the actual PRs in \Cref{appx:sec:pr-track-record}.
We use SciPy for L-BFGS-B and PyTorch for automatic differentiation.

\vspace{-1mm}
\subsection{Gaussian process (GP) regressor}
\vspace{-1mm}
Before training the GP regressor, we normalize each dimension $\calX_d$ into $[0, 1]$ for scale invariance and standardize $\vecy_n$ following the conventional zero-mean prior.
Following \citet{snoek2012practical}, we use the Mat\'{e}rn~5/2 kernel with automatic relevance determination (ARD), where the distance for categorical dimensions is the Hamming distance~\citep{hutter2011sequential}.
Fixing the kernel enables tensor-level optimization, such as caching; see \href{https://github.com/optuna/optuna/pull/6244}{\#6244} and \href{https://github.com/optuna/optuna/pull/6300}{\#6300} for details.
We fit kernel hyperparameters by maximum a posteriori (MAP) estimation with the heuristic log-prior in \Cref{appx:sec:gp-basics}, using L-BFGS warm-started from the previous trial's solution.
We optimize log-transformed hyperparameters to remove box constraints and stabilize MAP estimation.
The prior suggested by \citet{hvarfner2024vanilla} is not used in our pipeline because it did not yield a significant improvement (\Cref{fig:log-prior-bench-rank} in \Cref{appx:sec:gp-basics}).

We model each objective and constraint with an independent GP, as is common~\citep{gardner2014bayesian,gelbart2014bayesian,hernandez2015predictive,eriksson2021scalable,watanabe2022c}.
This simplifies the implementation of a GPBO pipeline and avoids multi-output GPs~\citep{bonilla2007multi,watanabe2025derivation}, which introduce $O(M^2)$ additional task-covariance parameters.
With limited data, these parameters are weakly identified, making it hard to achieve meaningful performance gains over independent models, as reported by \citet{zhang2023dependence}.
We compute each GP posterior exactly instead of using conjugate gradients with tolerance-based early stopping~\citep{wang2019exact} because Python for-loop overhead dominates for $N \leq 300$.

\begin{figure}[t]
  \centering
  \begin{forest}
    ans/.style={edge label={node [midway, sloped, above, font=\scriptsize\itshape, inner sep=1.5pt] {#1}}},
    for tree={
      grow'=east,
      draw,
      rounded corners=2pt,
      align=center,
      font=\footnotesize,
      anchor=west,
      child anchor=west,
      parent anchor=east,
      l sep=11mm,
      s sep=1mm,
      inner xsep=4pt,
      inner ysep=1.5pt,
      edge={-latex, thin},
    },
    where n children=0{dashed, inner ysep=0.2pt, font=\fontsize{8pt}{8pt}}{},
    [{Single- or Multi-Objective?}
      [Constraints Exist?, ans=single
        [{Running Trials Exist?}, ans=yes
          [\texttt{qLogCEI}, ans=yes]
          [\texttt{LogCEI}, ans=no]
        ]
        [{Running Trials Exist?}, ans=no
          [\texttt{qLogEI}, ans=yes]
          [\texttt{LogEI}, ans=no]
        ]
      ]
      [Constraints Exist?, ans=multi
        [{Running Trials Exist?}, ans=yes
          [\texttt{qLogCEHVI}, ans=yes]
          [\texttt{LogCEHVI}, ans=no]
        ]
        [{Running Trials Exist?}, ans=no
          [\texttt{qLogEHVI}, ans=yes]
          [\texttt{LogEHVI}, ans=no]
        ]
      ]
    ]
  \end{forest}
  \vspace{-1.2mm}
  \caption{
    AF selection in \texttt{GPSampler}.
    Each trial traverses the tree based on the number of objectives (single: $M = 1$, multi: $M > 1$), the presence of constraints (yes: $L > 0$, no: $L = 0$), and the presence of running trials (yes: $Q > 1$, no: $Q = 1$) to select the AF at the leaf.
  }
  \label{fig:af-selection-workflow}
  \vspace{-2.2mm}
\end{figure}
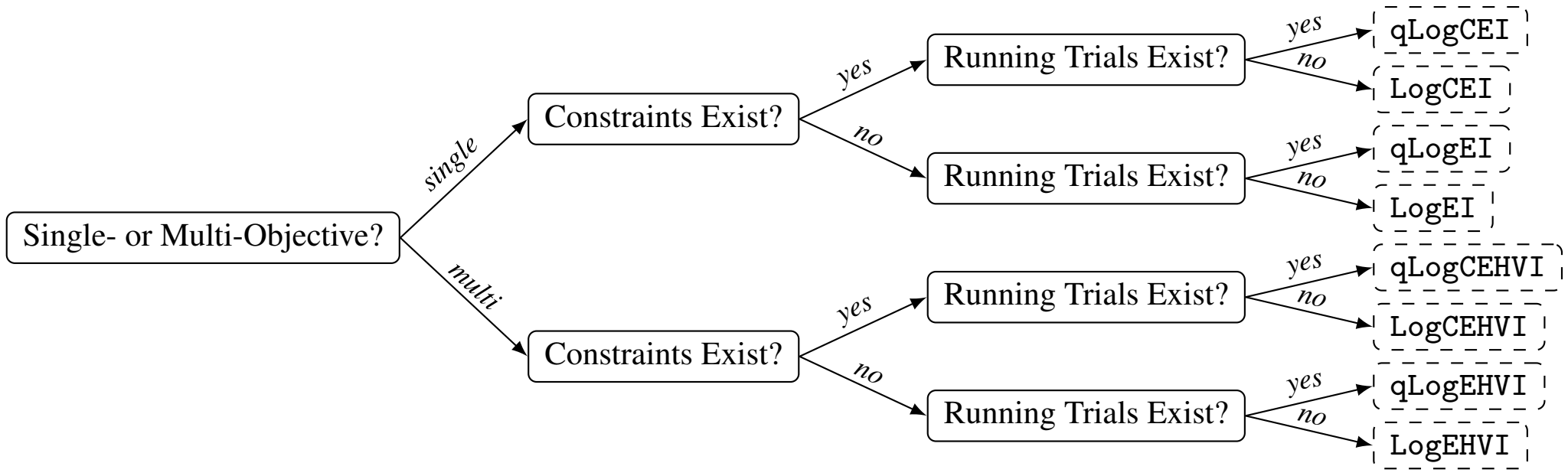

\vspace{-1mm}
\subsection{Acquisition functions (AFs)}
\vspace{-1mm}
We use the log-transformed expected improvement (EI) family~\citep{ament2023unexpected}, the most common choice.
\Cref{fig:af-selection-workflow} summarizes the AF selection workflow.

For single-objective optimization, we use \texttt{LogEI} with the numerically stable formulation by \citet{ament2023unexpected}.
For multi-objective optimization ($M>1$), we use \texttt{LogEHVI} (log-transformed expected hypervolume improvement).
Although \citet{deng2025expected} recently showed that EHVI admits an analytical form, Optuna 5.0 follows BoTorch's quasi-Monte Carlo (QMC) variant~\citep{daulton2020differentiable}.
Outcome constraints are handled by feasibility weighting~\citep{gardner2014bayesian,gelbart2014bayesian} for both single- (\texttt{LogCEI}) and multi-objective optimization (\texttt{LogCEHVI}).
With no feasible observations, we use the probability of feasibility as the AF following \citet{gardner2014bayesian}.

\vspace{-0.1mm}
For $q$-batch suggestion, we use \texttt{qLogEI}, \texttt{qLogEHVI}, \texttt{qLogCEI}, and \texttt{qLogCEHVI}.
Our pipeline uses \emph{sequential greedy} batch selection, the de facto choice for $q$-batch suggestion, known to be more sample-efficient than joint optimization~\citep{wilson2018maximizing,wada2019bayesian,daulton2020differentiable}.
Sequential greedy selects batch points $\vecx^{(1:Q)}$ one by one instead of all at once, so it naturally fits Optuna's per-trial suggestion interface.
See \Cref{appx:sec:af-basics} for the exact formulations.

\vspace{-0.1mm}
Although most implementations follow BoTorch's default settings, several implementation details differ.
See \href{https://github.com/optuna/optuna/pull/6069#issuecomment-2875949475}{PR\#6069} for \texttt{LogEHVI} and \href{https://github.com/optuna/optuna/pull/6744}{PR\#6744} for $q$-batch suggestion.
A notable change is to replace the fat operators~\citep{ament2023unexpected} used by BoTorch with their hard counterparts based on our benchmarking visualized in \Cref{fig:fat-bench} in \Cref{appx:sec:af-basics}.

\vspace{-1.2mm}
\subsection{Acquisition function optimization}
\vspace{-1.2mm}
We choose the best $\vecx$ from $10$ independent local searches.
Each run starts from a different point, chosen as follows: we first draw $2048$ points from the Sobol sequence and evaluate their AF values.
Discrete and categorical dimensions are rounded to their closest grid points.
The best point is kept as a starting point, while the remaining $9$ starting points are sampled without replacement with probability proportional to $\alpha_i / \alpha_{\max}$, where $\alpha_i$ is the AF value at the $i$-th Sobol candidate and $\alpha_{\max} \coloneqq \max_j \alpha_j$.
Here, $\alpha$ is the AF value before log transformation, e.g., \texttt{EI} for single-objective optimization.

\vspace{-0.1mm}
We then start a local search from each starting point using L-BFGS-B for continuous dimensions and a coordinate-wise search for discrete dimensions.
The coordinate-wise search optimizes along one dimension, using exhaustive search for categorical dimensions and for discrete dimensions with at most $16$ grid points.
For the remaining discrete dimensions, it applies Brent's method~\citep{brent1973algorithms} to a piecewise-linear interpolation of $\log \alpha$ over the grid.
L-BFGS-B and the coordinate-wise search are performed alternately until a local search yields no further improvement, capped at $100$ outer iterations.
Since L-BFGS-B requires a differentiable deterministic function, the reparameterization trick~\citep{rezende2014stochastic,wilson2017reparameterization,daulton2020differentiable} is used to make QMC-based AFs such as $q$-batch AFs deterministic across all the local searches.

\vspace{-0.1mm}
We use several speedup techniques in the AF optimization phase, of which the following are the major ones.
First, we run all local searches simultaneously~\citep{irie2025batch}, batching the function/gradient evaluations requested by all local search instances into a single tensorized call to amortize the expensive AF evaluations.
Second, we use preconditioning.
Because the kernel is fixed to the Mat\'{e}rn~5/2 kernel with ARD, we can scale each dimension by $z_d \coloneqq x_d / \ell_d$ and search over the box $\prod_d [0, 1/\ell_d]$ using the learned length scales $\ell_d$.
This equalizes curvature across dimensions, improving the conditioning of the Hessian approximation used by L-BFGS-B.
Third, we cache AF values at visited grid points and the Cholesky factor of the GP posterior covariance matrix at the training points $\{\vecx_n\}_{n=1}^N$ and the points of running trials $\vecx^{(1:Q-1)}$.
See \Cref{appx:sec:gp-basics} for details.

\begin{figure}[t]
  \centering
  \includegraphics[width=\linewidth]{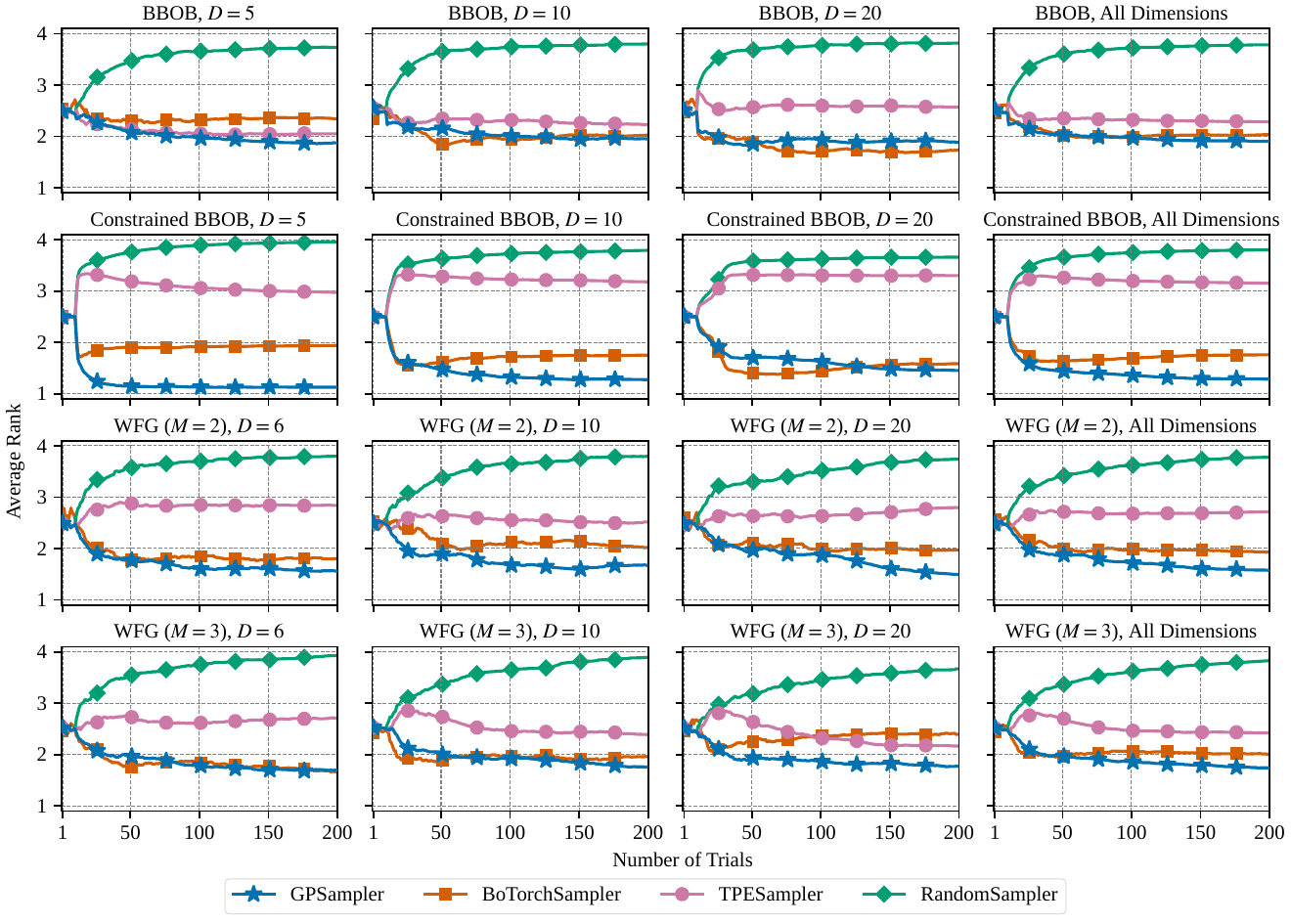}

  \vspace{-2mm}
  \caption{
    Average rank ($1$ is the best) on BBOB, CBBOB, and WFG over trials.
    We use $20$ random seeds per problem ($5$ for \texttt{BoTorchSampler}).
    The first three columns show results by search-space dimension, and the rightmost column averages over all dimensions within each row.
    \texttt{GPSampler} has a modest lead over \texttt{BoTorchSampler} often with a wider gap at larger trial budgets.
  }
  \label{fig:average-rank}
  \vspace{-1mm}
\end{figure}

\section{Performance benchmarking}

\vspace{-1mm}
We evaluate the optimization performance and runtime of \texttt{GPSampler} in Optuna 5.0.0 on single- and multi-objective benchmarks, including problems with outcome constraints.
We compare \texttt{GPSampler} with \texttt{BoTorchSampler}, using \texttt{TPESampler} and \texttt{RandomSampler} as additional baselines.

\vspace{-1mm}
\subsection{Benchmarking setup}

\vspace{-1mm}
All four samplers use their default algorithmic settings.
We use three benchmark suites from OptunaHub~\citep{ozaki2025optunahub}.
We evaluate $24$ BBOB and $54$ constrained BBOB (CBBOB) functions at each search-space dimension $D \in \{5, 10, 20\}$, using instance ID $1$.
This gives $24 \times 3 = 72$ and $54 \times 3 = 162$ problems, respectively.
On WFG, we evaluate $9$ functions over $D \in \{6, 10, 20\}$ and objective counts $M \in \{2, 3\}$, yielding $9 \times 3 \times 2 = 54$ problems.
We track the best-so-far objective value on BBOB, the best feasible value on CBBOB, and the observed Pareto-front hypervolume on WFG.
Each run has a budget of $200$ sequential trials.
For each problem, we run $20$ random seeds except for \texttt{BoTorchSampler}, which we evaluate with $5$ random seeds due to its evaluation cost.
To support reproducibility, we release the benchmark code.\footnote{\url{https://github.com/kAIto47802/optuna-gp-sampler-tech-report}}
Further details are provided in \Cref{appx:sec:experiment-setup}.

\subsection{Results and discussion}
\label{sec:results-and-discussion}

\vspace{-1.5mm}
\paragraph{Average rank.}
We rank the samplers by their best objective value or hypervolume.
On CBBOB, we use the best feasible objective value and rank runs with no feasible solution last.
Ties receive average ranks, which we then average across run combinations and equally weighted problems.
\Cref{fig:average-rank} shows the resulting average ranks.
After the random initialization phase, \texttt{GPSampler} generally outperforms \texttt{TPESampler} and \texttt{RandomSampler}, with the largest gaps on CBBOB.
\texttt{GPSampler} and \texttt{BoTorchSampler} track each other closely on BBOB, while \texttt{GPSampler} builds a modest lead on CBBOB and both WFG groups as optimization progresses.

\begin{figure}[t]
  \centering
  \includegraphics[width=0.98\linewidth]{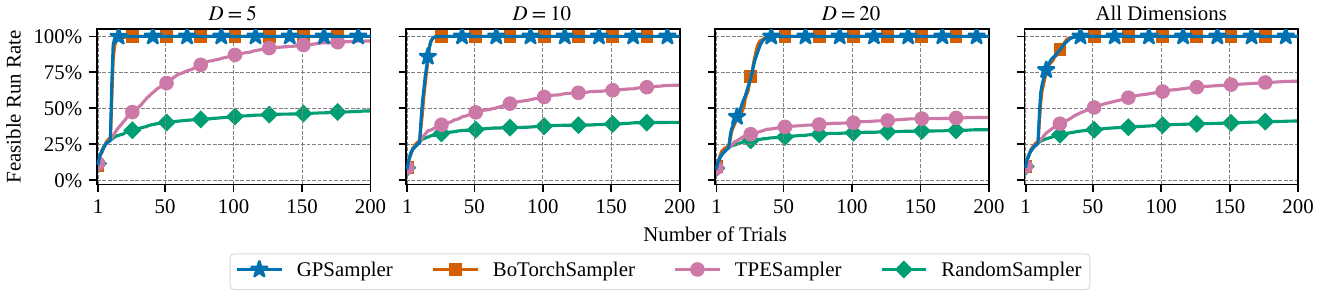}

  \vspace{-2.5mm}
  \caption{
    Fraction of runs that have found at least one feasible solution by each trial on CBBOB.
    The fraction is computed using all available random seeds for each sampler and averaged equally over problems.
    The rightmost panel averages over all dimensions.
    \texttt{GPSampler} and \texttt{BoTorchSampler} have similar discovery curves and both reach $100\%$ within $50$ trials at every dimension.
    Both achieve substantially higher fractions than \texttt{TPESampler} and \texttt{RandomSampler} over most of the trial budget.
  }
  \label{fig:constrained-bbob-feasibility}
  \vspace{-2mm}
\end{figure}

\paragraph{Feasible solution discovery.}
\Cref{fig:constrained-bbob-feasibility} shows that both \texttt{GPSampler} and \texttt{BoTorchSampler} find feasible solutions substantially sooner than \texttt{TPESampler} and \texttt{RandomSampler}.
Their discovery rates are similar across dimensions, reaching $100\%$ over all problems at trial $42$ for \texttt{GPSampler} and at trial $45$ for \texttt{BoTorchSampler}.
Once these two have found feasible solutions in all runs, differences in their average ranks reflect the objective values they achieve.

\begin{figure}[t]
  \centering
  \includegraphics[width=0.98\linewidth]{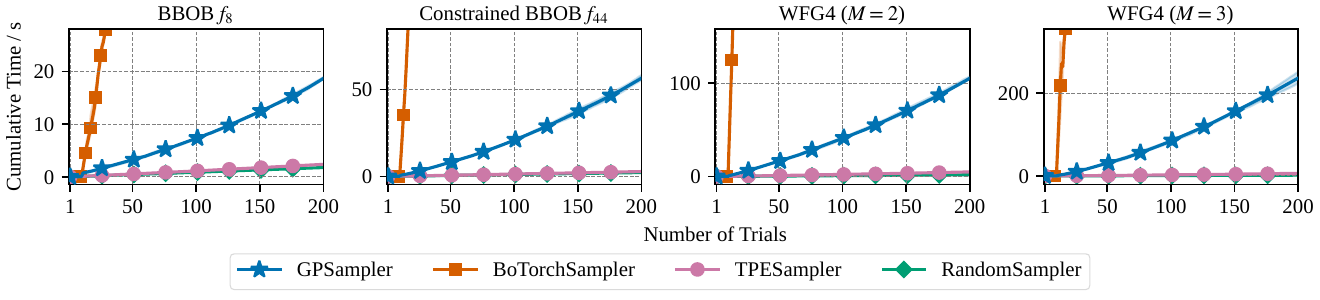}

  \vspace{-2.5mm}
  \caption{
    Cumulative runtime for serial runs on BBOB $f_8$, CBBOB $f_{44}$, and WFG4 with two and three objectives, all at $D=10$.
    The lines and shaded areas show the mean and the standard error over 5 random seeds.
    \texttt{BoTorchSampler} is substantially slower than \texttt{GPSampler} (especially on WFG4), although \texttt{GPSampler} is slower than \texttt{TPESampler} and \texttt{RandomSampler}.
  }
  \label{fig:runtime-serial}
  \vspace{-3mm}
\end{figure}

\vspace{-2mm}
\paragraph{Runtime.}
We select four representative problem settings at $D{=}10$ to cover unconstrained, constrained, and multi-objective optimization.
We use BBOB $f_8$ and CBBOB $f_{44}$, both with instance ID $1$, and WFG4 with $M \in \{2, 3\}$ objectives and $k{=}4$ position parameters.
We run the samplers serially with five shared random seeds per problem and report cumulative runtime.
\Cref{fig:runtime-serial} shows that, at matched trial counts after initialization, \texttt{GPSampler} takes longer than \texttt{TPESampler} and \texttt{RandomSampler} while running substantially faster than \texttt{BoTorchSampler}.
At the last common trial count in each panel, \texttt{GPSampler} achieves speedups of approximately $15\times$ (BBOB), $58\times$ (CBBOB), $91\times$ (WFG4, $M{=}2$), and $101\times$ (WFG4, $M{=}3$) over \texttt{BoTorchSampler}.
For reference, runtimes to collect $5$-seed full-suite in \Cref{fig:average-rank} for \texttt{BoTorchSampler} vs.\ \texttt{GPSampler} were $42.1$ vs.\ $2.3\,\mathrm{h}$ (BBOB), $1{,}475$ vs.\ $137\,\mathrm{h}$ (CBBOB), $417$ vs.\ $5\,\mathrm{h}$ (WFG, $M{=}2$), and $1{,}859$ vs.\ $18\,\mathrm{h}$ (WFG, $M{=}3$).
Unlike in \Cref{fig:runtime-serial}, these sums are not strictly controlled; see \Cref{appx:sec:experiment-setup} for more details.

\vspace{-1mm}
\section{Conclusion}
\vspace{-1mm}
We presented \texttt{GPSampler}, Optuna's native GPBO sampler stable since Optuna 5.0, covering common practical setups with a fixed pipeline.
Our CoC design not only limits dependencies and the maintenance surface but also enables implementation-level optimizations tailored to the fixed pipeline.
Our benchmarking results demonstrate that \texttt{GPSampler} achieves optimization performance comparable to or better than that of \texttt{BoTorchSampler} under their respective default configurations, with substantially reduced computational overhead.

\vspace{-1mm}

Going forward, our policy is to keep \texttt{GPSampler} compact and efficient rather than build a general-purpose GPBO framework.
While we continue to broaden its practical applicability, specialized algorithms and framework-level configurability are delegated to OptunaHub.
Accordingly, \texttt{GPSampler} is our official recommendation as the default GPBO pipeline in Optuna.
Finally, we hope that this paper's design rationale, empirical benchmarks, and self-contained GPBO primer (\Cref{appx:sec:gpbo-basics}) serve as a starting point for future contributors to understand, maintain, and extend \texttt{GPSampler}.

\newpage

\section*{Acknowledgments}
We thank Hideaki Imamura, Kaichi Irie, Naoto Mizuno, Masahiro Sakai, and Toshihiko Yanase for their insightful feedback and contributions to the implementation.

\bibliography{refs}


\appendix

\crefalias{section}{appendix}
\crefalias{subsection}{appendix}
\crefalias{subsubsection}{appendix}

\section{Broader impacts \& limitations}
\label{sec:limitations}

\paragraph{Optuna in the era of coding agents.}
A common perception is that HPO tools such as Optuna are becoming unnecessary because LLMs can directly suggest good hyperparameters.
We consider this a misreading of where each approach is strong.
The defaults an LLM reproduces were themselves obtained by systematic experimentation, and budget-matched studies report that classical optimizers retain advantages in sample efficiency, convergence speed, and avoidance of catastrophic trial failures within bounded search spaces~\citep{ferreira2026can,rodrigues2026llm}.
In particular, \citet{rodrigues2026llm} attribute the apparent gain of LLM-based tuning to the quality of the warm-start configuration rather than to the LLM's own search.
The two are complementary: an LLM is well suited to framing an experiment, i.e., deciding which parameters matter and specifying plausible ranges and priors, while an optimizer such as \texttt{GPSampler} is well suited to spending a limited evaluation budget inside that space.
This division of labor already underlies recent work on LLM-guided BO and agentic scientific discovery~\citep{hamazaki2026knowledge,pu2026principle,qu2026bilevel}.
We thus expect coding agents to broaden rather than replace the role of Optuna, adding an agent-driven invocation mode alongside its established use by practitioners.

\paragraph{GPSampler's practical setting coverage.}
\texttt{GPSampler} in Optuna 5.0 does not support several problem formulations of practical interest, such as input constraints~\citep{lam2018advances}, noise-aware AFs for noisy objectives~\citep{daulton2021parallel,parker2022automated}, and multi-fidelity optimization~\citep{swersky2014freeze}.
On the algorithmic side, \texttt{GPSampler} omits warping methods discussed by \citet{snoek2014input} and \citet{cowen2022hebo}, multi-task GP modeling~\citep{bonilla2007multi,swersky2013multi,watanabe2025derivation} including the Gaussian copula transformation~\citep{salinas2020quantile}, high-dimensional handling such as SAASBO~\citep{eriksson2021high} and TuRBO~\citep{eriksson2019scalable}, and scalable GP approximations~\citep{burt2020convergence,lin2026empirical} for large $N$.
Consistent with the CoC design, these settings are left to OptunaHub packages rather than to configuration knobs in Optuna core.

Potential future work includes pruned-trial handling (partially related to multi-fidelity optimization), lightweight many-objective optimization via hypervolume approximation, and warping methods.
We recognize that HEBO~\citep{cowen2022hebo}, the current state-of-the-art GPBO algorithm~\citep{turner2021bayesian}, uses the Kumaraswamy CDF~\citep{kumaraswamy1980generalized} for input warping and Box-Cox~\citep{box1964analysis}/Yeo-Johnson~\citep{yeo2000new} for output warping, but we have not tested these warpings yet.
For many-objective problems, BoTorch employs the box decomposition approximation~\citep{watanabe2025approximation} because the number of hyperrectangles grows as $O(|\calP_N|^{\floor{\frac{M + 1}{2}}})$~\citep{lacour2017box} with $\calP_N$ being the Pareto front of the $N$ observations (see \Cref{appx:sec:af-basics}), whereas \texttt{GPSampler} does not adopt it.
Relatedly, \citet{watanabe2026no} recently proposed to replace the sigmoid relaxation of feasibility in constrained $q$-batch AFs with an exact treatment, which is a promising direction for future implementation of \texttt{qLogCEI} and \texttt{qLogCEHVI}.

\paragraph{Optuna's default sampler.}
\texttt{GPSampler} is not intended to replace \texttt{TPESampler} as Optuna's default sampler.
\texttt{TPESampler} handles conditional and dynamic search spaces natively~\citep{bergstra2011algorithms} and supports multi-objective~\citep{ozaki2020multiobjective,ozaki2022multiobjective}, constrained~\citep{watanabe2022c,watanabe2026optuna}, and multi-fidelity~\citep{falkner2018bohb} optimization, so it covers a considerably wider range of use cases.
\texttt{TPESampler} also requires neither SciPy nor PyTorch and has thus fewer dependencies than \texttt{GPSampler}.
\texttt{GPSampler} is instead a complementary option that offers stronger sample efficiency, especially in low-budget and non-hierarchical regimes.

\paragraph{Experiment coverage.}
Our benchmarks are limited to synthetic, noiseless functions over continuous search spaces with $D \le 20$, $M \le 3$, and a budget of $200$ sequential trials.
Accordingly, its performance remains to be evaluated with categorical or integer parameters, under observation noise, and at higher dimensions or larger budgets.

\section{Basics of Gaussian process-based Bayesian optimization}
\label{appx:sec:gpbo-basics}

This section reviews Gaussian process regression and the design and optimization of acquisition functions in Bayesian optimization.
We also discuss numerical stability and runtime considerations from the development of \texttt{GPSampler}.

\subsection{Gaussian process regression}
\label{appx:sec:gp-basics}

\paragraph{Kernel.}
In this paper, we exclusively use the following Mat\'{e}rn~5/2 kernel with ARD:
\begin{equation}
    k(\vecx, \vecx^\prime) = \varf \biggl(
        1 + \sqrt{5 r^2(\vecx, \vecx^\prime)} + \frac{5}{3}r^2(\vecx, \vecx^\prime)
    \biggr)
    \exp\biggl(
        -\sqrt{5 r^2(\vecx, \vecx^\prime)}
    \biggr),
\end{equation}
where $\varf \in \mathbb{R}_+$ is the signal variance, $\ell_d \in \mathbb{R}_+$ is the length scale, and the distance function is computed as $r^2(\vecx, \vecx^\prime) \coloneqq \sum_{d=1}^D \frac{\delta_d(x_d, x^\prime_d)}{\ell_d^2}$ and the distance metric $\delta_d$ is computed as:
\begin{equation}
    \delta_d(x_d, x_d^\prime) \coloneqq \begin{cases}
        (x_d - x_d^\prime)^2 & \text{if the dimension $d$ is numerical} \\
        \mathbb{I}[x_d \neq x_d^\prime] & \text{if the dimension $d$ is categorical}
    \end{cases}.
\end{equation}
The categorical distance is measured by the Hamming distance.

\paragraph{Gaussian process posterior.}
For notational simplicity, we denote $\calN(\vecmu, \matSigma)$ as the Gaussian distribution with the mean vector $\vecmu$ and the covariance matrix $\matSigma$ and $\calN(\vecz | \vecmu, \matSigma)$ as its probability density function.
We also denote $Y_N \coloneqq \{y_n\}_{n=1}^N \in \mathbb{R}^N$ in the single-objective case\footnote{
    In the multi-objective case, $Y_N \in \mathbb{R}^{N\times M}$ stacks the observations of all $M$ objectives column-wise.
} and drop the output index from kernel hyperparameters $\varn$, $\varf$ and $\vecell$ for simplicity. 
GP, denoted as $f \sim \mathcal{GP}(0, k)$, implies the prior $p(F_N) = \calN(F_N | \veczero_N, K_N)$ over any finite set of $N$ function evaluations $F_N \coloneqq \{f(\vecx_n)\}_{n=1}^N$ with $(K_N)_{i,j}\coloneqq k(\vecx_i, \vecx_j)$.
Marginalizing $F_N$ out of the likelihood $p(Y_N | F_N) = \calN(Y_N | F_N, \varn I_N)$ gives the marginal likelihood $p(Y_N) = \int p(Y_N | F_N) p(F_N) dF_N = \calN(Y_N | \veczero_N, C_N)$ with $C_N \coloneqq K_N + \varn I_N$ and a noise variance $\varn \in \mathbb{R}_+$.
Since $Y_N$ and the latent function value at a new input $\vecx_\star$, written $f(\vecx_\star)$, are jointly Gaussian,
\begin{equation}
    \begin{bmatrix} Y_N \\ f(\vecx_\star) \end{bmatrix} \sim \calN\left(\veczero_{N+1}, \begin{bmatrix} C_N & k_\star \\ k_\star^\top & \varf \end{bmatrix}\right), \quad (k_\star)_n \coloneqq k(\vecx_n, \vecx_\star), \quad k(\vecx_\star, \vecx_\star) = \varf,
\end{equation}
applying the standard Gaussian conditioning identity
\begin{equation}
    \vecz_a | \vecz_b \sim \calN\bigl(\vecmu_a + \matSigma_{ab}\matSigma_{bb}^{-1}(\vecz_b - \vecmu_b),\ \matSigma_{aa} - \matSigma_{ab}\matSigma_{bb}^{-1}\matSigma_{ba}\bigr)
    \label{eq:gauss-conditioning-formula}
\end{equation}
to $f(\vecx_\star)$ given $Y_N$ recovers the predictive posterior
\begin{equation}
    f(\vecx_\star) | Y_N \sim \calN\bigl(\mu(\vecx_\star),\ \sigma^2(\vecx_\star)\bigr),
\end{equation}
where $\mu(\vecx_\star) \coloneqq k_\star^\top C_N^{-1} Y_N \in \mathbb{R}$, and $\sigma^2(\vecx_\star) \coloneqq \varf - k_\star^\top C_N^{-1} k_\star \in \mathbb{R}_+$.

\paragraph{Conditional Gaussian process regression.}
For $q$-batch suggestion with $Q>1$, $\vecx^{(1)},\ldots,\vecx^{(Q-1)}$ represent the inputs of the $Q-1$ running trials.
For these inputs, we define the kernel vectors and matrix
\begin{equation}
    \begin{aligned}
        k^{(i)} &\coloneqq [k(\vecx^{(i)}, \vecx_1), \dots, k(\vecx^{(i)}, \vecx_N)]^\top \in \mathbb{R}^N, \\
        k^{(1:Q-1)} &\coloneqq [k^{(1)}, \dots , k^{(Q-1)}] \in \mathbb{R}^{N \times (Q-1)}, \\
        (K^{(1:Q-1)})_{i,j} &\coloneqq k(\vecx^{(i)},\vecx^{(j)}),
    \end{aligned}
\end{equation}
with $k_\star^{(i)} \coloneqq k(\vecx_\star, \vecx^{(i)})$ and $(k_\star^{(1:Q-1)})_i \coloneqq k_\star^{(i)}$.
Then the posterior mean vector
\begin{equation}
    \vecmu^{(1:Q-1)} \coloneqq (k^{(1:Q-1)})^\top C_N^{-1} Y_N \in \mathbb{R}^{Q-1}
\end{equation}
and the posterior covariance matrix and cross-covariance vector
\begin{equation}
    \begin{aligned}
        \matSigma^{(1:Q-1)} &\coloneqq K^{(1:Q-1)} - (k^{(1:Q-1)})^\top C_N^{-1} k^{(1:Q-1)} \in \mathbb{R}^{(Q-1) \times (Q-1)}, \\
        \matSigma_\star^{(1:Q-1)} &\coloneqq k_\star^{(1:Q-1)} - (k^{(1:Q-1)})^\top C_N^{-1} k_\star \in \mathbb{R}^{Q-1}
    \end{aligned}
\end{equation}
give the joint posterior over the running trials $\vecf^{(1:Q-1)} \coloneqq [f(\vecx^{(1)}), \dots, f(\vecx^{(Q-1)})]^\top$ and any further point $\vecx_\star$.
Given the points of running trials $\vecx^{(1)}, \dots, \vecx^{(Q-1)}$ and the conditioning formula in \Cref{eq:gauss-conditioning-formula}, $f(\vecx_\star)$ conditioned on their fantasy sample $\tilde{\vecf}^{(1:Q-1)} \in \mathbb{R}^{Q-1}$ follows
\begin{equation}
    \begin{aligned}
        f(\vecx_\star) | \tilde{\vecf}^{(1:Q-1)}, Y_N \sim \calN\bigl(&\mu(\vecx_\star) + (\matSigma_\star^{(1:Q-1)})^\top (\matSigma^{(1:Q-1)})^{-1} (\tilde{\vecf}^{(1:Q-1)} - \vecmu^{(1:Q-1)}), \\
        &\sigma^2(\vecx_\star) - (\matSigma_\star^{(1:Q-1)})^\top (\matSigma^{(1:Q-1)})^{-1} \matSigma_\star^{(1:Q-1)}\bigr).
    \end{aligned}
    \label{eq:conditional-gp-posterior}
\end{equation}
This formula enables a significant speedup of the $q$-batch AFs through the Cholesky factor cache in \Cref{sec:design-choices}.
See \href{https://github.com/optuna/optuna/pull/6721}{PR\#6721} for more details.

\paragraph{Kernel hyperparameter optimization.}
The kernel hyperparameters $\vectheta \coloneqq [\vecell, \varf, \varn]$ are fit by maximizing the log marginal likelihood
\begin{equation}
    \log p(Y_N | \vectheta) = \log \calN(Y_N | \veczero_N, C_N(\vectheta)) = -\frac{1}{2}
    \bigl(
        \log|C_N(\vectheta)| + Y_N^\top C_N(\vectheta)^{-1} Y_N + \underbrace{N \log 2\pi}_{=\mathrm{const.}}\,
    \bigr).
\end{equation}
The optimization of $\veceta \coloneqq \log (\vectheta - \vectheta_{\mathrm{low}})$, where $\vectheta_{\mathrm{low}}$ is the lower bound of $\vectheta$ (e.g., $10^{-6}$ for $\varn$), over the log-transformed space eliminates the box constraints and stabilizes the optimization behavior.
In practice, we optimize $\log p(Y_N | \vectheta) + \log p(\vectheta)$ instead where $\log p(\vectheta)$ is the kernel hyperparameter prior to avoid overfitting.
Our implementation uses the triangular solve with the Cholesky decomposition $C_N = L_C L_C^\top$ for numerical stability.

\begin{figure}[t]
  \centering
  \includegraphics[width=0.94\linewidth]{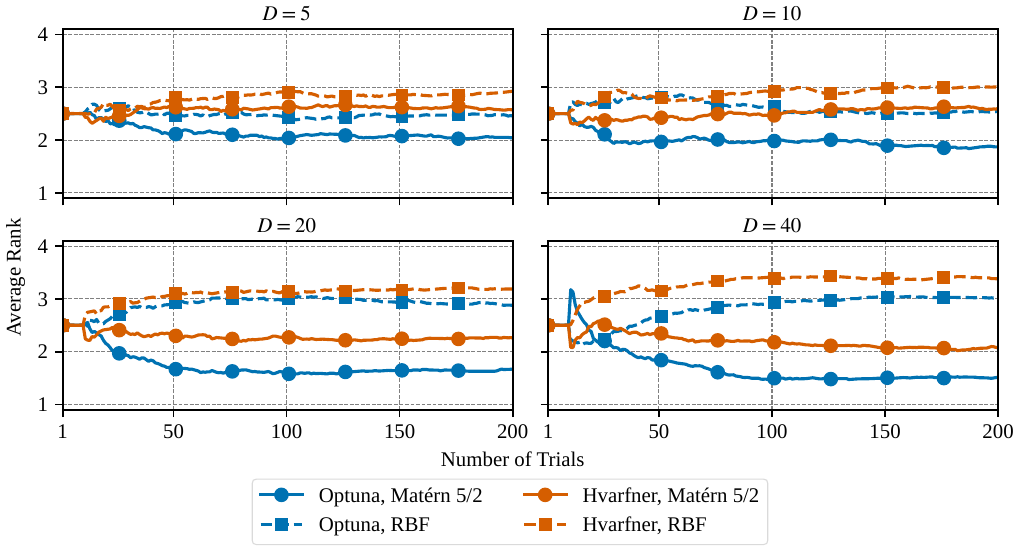}
  \caption{
    Average rank over trials of the Optuna kernel hyperparameter prior and the prior proposed by \citet{hvarfner2024vanilla}.
    Ranks are averaged over all $24$ \href{https://hub.optuna.org/benchmarks/bbob/}{\texttt{bbob}} functions and $10$ random seeds per dimension.
    Since \citet{hvarfner2024vanilla} reported that their prior aligns better with the RBF kernel, we also evaluate the RBF kernel.
    The prior of \citet{hvarfner2024vanilla} does not yield a significant improvement over ours.
    The individual results are discussed in \href{https://github.com/optuna/optuna/issues/6255}{Issue\#6255}.
  }
  \label{fig:log-prior-bench-rank}
\end{figure}

\paragraph{Kernel hyperparameter prior.}
The kernel prior $p(\vectheta)$ suppresses the overfitting of the length scales $\ell_d$, signal variance $\varf$, and noise variance $\varn$.
Optuna 5.0 uses the following heuristic log-prior:
\begin{equation}
    \log p(\vecell, \varf, \varn) = -0.1\sum_{d=1}^D \left(\frac{1}{\ell_d^2} + \ell_d^2\right) + \log \Gamma(\varf | 2, 1) + \log \Gamma(\varn | 1.1, 30),
\end{equation}
where $\Gamma(x | \kappa, \beta) \propto x^{\kappa - 1}\exp(-\beta x)$ denotes the shape-rate Gamma density.
The lower bound of $\varn$ is fixed at $10^{-6}$ to avoid numerical instability, while $\varn$ is fixed to this lower bound for deterministic (noiseless) objective cases.
The heuristic above was originally determined by modifying \href{https://github.com/meta-pytorch/botorch/blob/v0.9.0/botorch/models/utils/gpytorch_modules.py}{the default log-prior used in BoTorch 0.9} based on benchmarking mostly on a sphere function and HPOLib~\citep{klein2019tabular}.
The term $1/\ell_d^2 + \ell_d^2$ was motivated by poor performance on HPOLib whose search space is fully discrete.
This term penalizes each $\ell_d$ for being either too small (collapsing to a near-white-noise kernel) or too large (collapsing to a near-constant kernel along dimension $d$).
\Cref{fig:log-prior-bench-rank} shows the performance of our prior against the prior proposed by \citet{hvarfner2024vanilla}.

\subsection{Acquisition functions}
\label{appx:sec:af-basics}

\paragraph{Assumptions.}
We consistently assume the independence between each objective and constraint, factorizing $p(f(\vecx) | Y_N) = \prod_{m=1}^{M} p(f_m(\vecx) | (Y_N)_{:, m})$ with $Y_N \coloneqq [\vecy_1, \dots, \vecy_N]^\top \in \mathbb{R}^{N \times M}$.
Additionally, we assume that all objectives are to be minimized in this section for consistency, although Optuna's AF implementation assumes maximization internally.
Following \citet{ament2023unexpected}, we maximize $\log \alpha(\vecx)$.
We suppress the conditioning on $\calD_N$ in AFs and posterior for brevity.

\paragraph{Utility \& Acquisition functions.}
AFs in the EI family can be generally written as:
\begin{equation}
    \alpha(\vecx) = \int u(\vecf) d\mathbb{P}(f(\vecx) | Y_N),
\end{equation}
where $u: \mathbb{R}^M \rightarrow \mathbb{R}$ is the utility function, $\mathbb{P}(f(\vecx) | Y_N)$ is the posterior probability measure, and $\vecf \in \mathbb{R}^M$ denotes a latent objective vector, i.e., a possible value of $f(\vecx)$ under the posterior.
$q$-batch AFs are formulated by replacing $u(\vecf)$ with $u(\vecf^{(1:Q-1)}, \vecf)$ where $\vecf^{(1:Q-1)} \coloneqq [\vecf^{(1)}, \dots, \vecf^{(Q-1)}]^\top \in \mathbb{R}^{(Q-1) \times M}$ and $\vecf^{(q)} \coloneqq f(\vecx^{(q)})$.
Since we use sequential greedy, $q$-batch AFs optimize:
\begin{equation}
    \alpha(\vecx | \vecx^{(1:Q-1)}) = \int (
        \underbrace{u(\vecf^{(1:Q-1)}, \vecf) - u(\vecf^{(1:Q-1)})}_{
            \Delta u(\vecf | \vecf^{(1:Q-1)})
        }
    ) \underbrace{d\mathbb{P}(f(\vecx^{(1)}), \dots, f(\vecx^{(Q-1)}), f(\vecx) | Y_N)}_{
        = d\mathbb{P}(\vecf | Y_N, \vecf^{(1:Q-1)}) \times d\mathbb{P}(\vecf^{(1:Q-1)} | Y_N)
    }.
    \label{eq:q-batch-acqf-basic}
\end{equation}
Here, we overload the notation of the utility function $u$ to accept varying input dimensions for brevity.
By the chain rule of probability, once $\vecf^{(1:Q-1)}$ is sampled, $\vecf$ can be conditioned on it via the conditional GP regression, which speeds up the joint posterior sampling.

\paragraph{Single-objective optimization (\texttt{LogEI}).}
For $M = 1$, we use \texttt{LogEI}, whose utility is:
\begin{equation}
    u^{\texttt{EI}}(f; f^{\min}) = \relu(f^{\min} - f), \quad f^{\min} \coloneqq \min \{y_n\}_{n=1}^N, \quad 
    \relu(z) \coloneqq \max(0, z),
\end{equation}
where its integral under the Gaussian posterior is analytically tractable.
Because na\"ive EI values frequently underflow to zero in high-dimensional spaces or when top observations are highly concentrated, i.e., $| f^{\min} - \mu(\vecx) | \ll 1$,~\citep{ament2023unexpected}, it is necessary to directly calculate the logarithm of EI using stable asymptotic approximations to preserve the gradient.
Writing $z \coloneqq (f^{\min} - \mu(\vecx))/\sigma(\vecx)$, we compute \texttt{LogEI} as:
\begin{equation}
    \texttt{LogEI}(\vecx; f^{\min}) = \log \sigma(\vecx) +
    \begin{dcases}
        \log\bigl(\phi(z) + z\Phi(z)\bigr) & (z \geq z_0) \\
        -\frac{z^2}{2} - \frac{\log 2\pi}{2} + \log\Bigl(1 + \sqrt{\frac{\pi}{2}}\, z\, \texttt{erfcx}\bigl(-z/\sqrt{2}\bigr)\Bigr) & (z < z_0)
    \end{dcases}
    \label{eq:log-h}
\end{equation}
where $\phi$ and $\Phi$ are the standard Gaussian PDF and CDF, respectively, and $z_0 \coloneqq -25$.
Here, $\texttt{erfc}(z) \coloneqq 2\Phi(-\sqrt{2}\,z)$ is the complementary error function, and $\texttt{erfcx}(z) \coloneqq \exp(z^2)\texttt{erfc}(z)$ is its scaled form.
\Cref{eq:log-h} is the first two cases of Eq. (9) by \citet{ament2023unexpected}, where the first case is evaluated as $\log(\frac{1}{2} z\, \texttt{erfc}(-z/\sqrt{2}) + \phi(z))$ and the second case is evaluated as shown in \Cref{eq:log-h} instead of the $\texttt{log1mexp}$ expression.
We take the switching point at $z_0 = -25$ instead of their $-1$ because the cancellation in the first case inflates the relative error by only $O(z^2)$, so the first case still retains $12$ significant digits at $z = z_0$ in double precision.
Concretely, the relative error there is $\varepsilon_0 \times z_0^2 \approx 1.4 \times 10^{-13}$ with the machine epsilon $\varepsilon_0$.
Additionally, we omit their third case, which is activated only for $z \leq -1/\sqrt{\varepsilon_0} \simeq -6.7 \times 10^{7}$.
Since $-z^2/2$ dominates the $-2\log |z|$ term there, \Cref{eq:log-h} still agrees with the original formula to $13$ significant digits there.
This modification expands the effective domain for the first case, speeding up the throughput by reducing the \texttt{erfcx} calls.
See \href{https://github.com/optuna/optuna/pull/6248}{PR\#6248} for more details.

\begin{figure}[t]
  \centering
  \includegraphics[width=\linewidth]{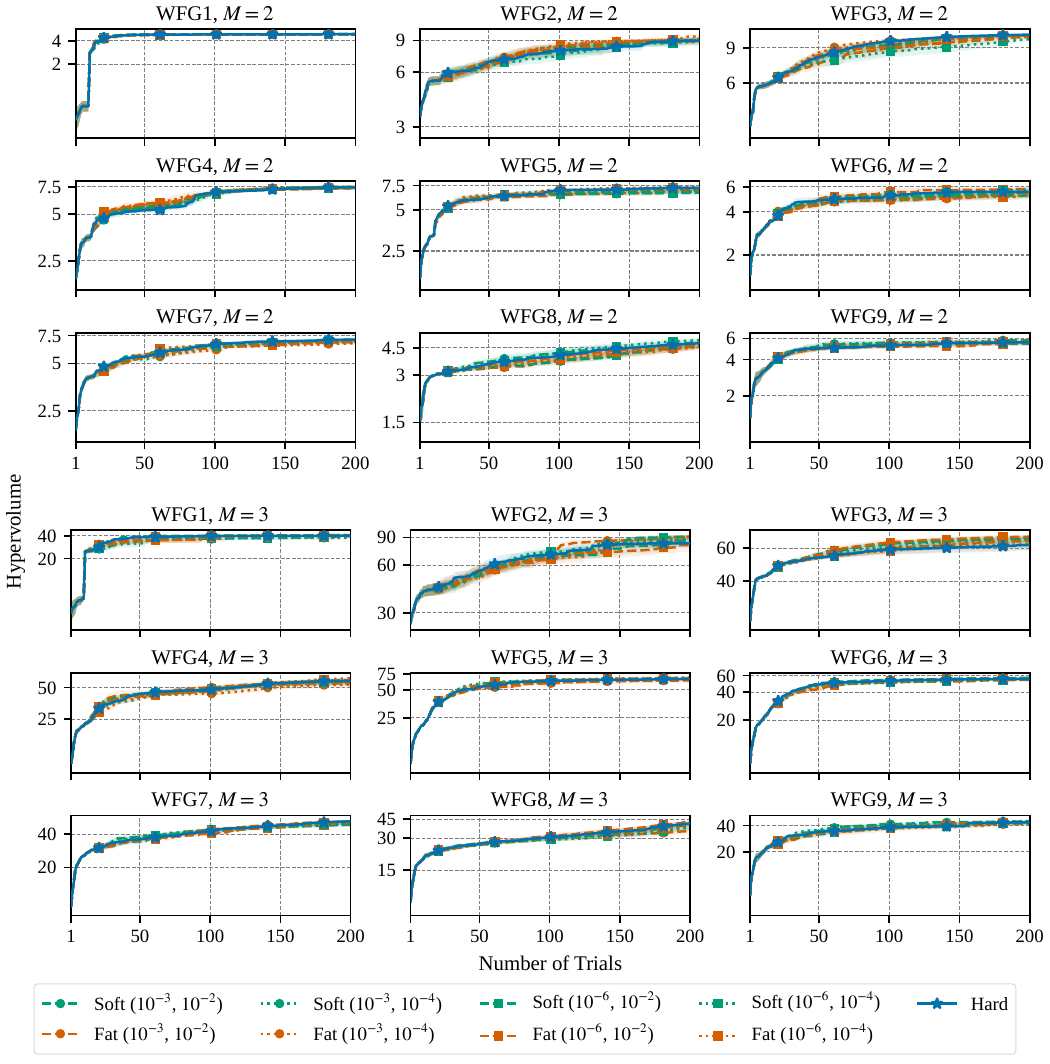}
  \caption{
    Hypervolume over trials of \texttt{LogEHVI} on \texttt{WFG1}--\texttt{WFG9} using the hard operators (\texttt{relu}, \texttt{min}) and the soft/fat counterparts~\citep{ament2023unexpected} with the smoothing temperatures $(\tau_{\mathrm{relu}}, \tau_{\mathrm{min}})$.
    The upper and lower blocks show bi- and tri-objective problems, respectively.
    The curves and shaded areas show the mean and standard error over $5$ random seeds.
    The hard operators perform comparably to the soft/fat variants, thus not justifying the introduction of two additional tunable parameters.
  }
  \label{fig:fat-bench}
\end{figure}

\paragraph{Multi-objective optimization (\texttt{LogEHVI}).}
For $M > 1$, we use \texttt{LogEHVI}, whose utility is the hypervolume improvement (HVI) over the current Pareto front.
Given a reference point $\vecr \coloneqq \max \{0.9\, \vecy^{\max}, 1.1\, \vecy^{\max}\} \in \mathbb{R}^M$ where $\max$ here is the element-wise maximum and $\vecy^{\max}$ is the element-wise maximum over observed $Y_N$, denote the hypervolume function of a set of points $Y$ s.t. each element $\vecy \in \mathcal{Y} \coloneqq (-\infty, \vecr)$ as $V(Y, \vecr): 2^{\mathcal{Y}} \rightarrow \mathbb{R}_{\geq 0}$.
By definition, $V(Y_N, \vecr) = V(\calP_N, \vecr)$ where $\calP_N \coloneqq \{\vecy_n \in Y_N \mid \nexists \vecy_i \in Y_N ~\mathrm{s.t.}~ \vecy_i \prec \vecy_n\}$ is the Pareto front of $Y_N$.
Then the utility of \texttt{LogEHVI} is defined by HVI:
\begin{equation}
    u^{\texttt{EHVI}}(\vecf; Y_N, \vecr) = V(Y_N \cup \{\vecf\}, \vecr) - V(Y_N, \vecr).
\end{equation}
As proposed by \cite{lacour2017box}, the HVI calculation is more efficient using box decomposition.
This algorithm partitions the non-dominated space $\{\vecy \in \mathcal{Y} \mid \calP_N \nprec \vecy\}$ into $H$ disjoint hyperrectangles $\{[\vecb_h^{\mathrm{low}}, \vecb_h^{\mathrm{up}}]\}_{h=1}^{H}$. See Figure 1 in \cite{watanabe2025approximation} for visual understanding.
Using the set of hyperrectangles, HVI is calculated as: 
\begin{equation}
    u^{\texttt{EHVI}}(\vecf; Y_N, \vecr) = \sum_{h=1}^{H} \prod_{m=1}^{M} \relu\bigl((\vecb_h^{\mathrm{up}})_m - (\vecb_h^{\mathrm{low}})_m - \relu(f_m - (\vecb_h^{\mathrm{low}})_m)\bigr),
    \label{eq:hvi-box}
\end{equation}
where $f_m$, $(\vecb_h^{\mathrm{low}})_m$, and $(\vecb_h^{\mathrm{up}})_m$ denote the $m$-th elements for each.
Although \Cref{eq:hvi-box} looks different from Eq. (1) in \cite{daulton2020differentiable}, we adopted this formulation for speedup; see \href{https://github.com/optuna/optuna/pull/6257/}{PR\#6257} for details.
We approximate \texttt{LogEHVI} by QMC sampling following \citet{daulton2020differentiable} and compute \texttt{LogEHVI} as:
\begin{equation}
    \texttt{LogEHVI}(\vecx; Y_N, \vecr) = \log \frac{1}{S}\sum_{s=1}^{S} u^{\texttt{EHVI}}(\tilde{\vecf}_s; Y_N, \vecr), \quad \tilde{\vecf}_s \sim \calN(\vecmu(\vecx), \matSigma(\vecx)),
    \label{eq:af-eq}
\end{equation}
where $\vecmu(\vecx) = [\mu_1(\vecx), \dots, \mu_M(\vecx)]^\top$ and $\matSigma(\vecx)$ are the posterior mean and covariance matrix of $f(\vecx) | Y_N$, respectively, and $\matSigma(\vecx) = \mathrm{diag}[(\sigma_1(\vecx))^2, \dots, (\sigma_M(\vecx))^2]$ in \texttt{GPSampler} due to the independence assumption.
Several implementation details are different from the BoTorch default; see \href{https://github.com/optuna/optuna/pull/6069#issuecomment-2875949475}{PR\#6069} for details.
A major change is to replace fat operators~\citep{ament2023unexpected} with the hard counterparts based on the results in \Cref{fig:fat-bench}.

\paragraph{Constrained optimization (\texttt{LogCEI}, \texttt{LogCEHVI}).}
Constraints are handled by feasibility weighting~\citep{gardner2014bayesian,gelbart2014bayesian}:
\begin{equation}
    u(\vecf, \vecg) = u(\vecf) \mathbb{I}[\vecg \preceq \veczero_L] = u(\vecf) \prod_{l=1}^{L} \mathbb{I}[g_l \leq 0],
\end{equation}
where $g_l$ is the $l$-th constraint value and we assume the threshold is zero even after the standardization for notational simplicity.
The independence assumption between each objective and constraint factorizes the log-expectation:
\begin{equation}
    \begin{aligned}
        \texttt{LogCEI}(\vecx; f^{\min}_{\Omega}) &= \texttt{LogEI}(\vecx; f^{\min}_{\Omega}) + \sum_{l=1}^L \log \Phi\biggl(
            -\frac{\mu_l(\vecx)}{\sigma_l(\vecx)}
        \biggr),\\
        \texttt{LogCEHVI}(\vecx; Y_{N, \Omega}, \vecr) &= \texttt{LogEHVI}(\vecx; Y_{N,\Omega}, \vecr) + \sum_{l=1}^L \log \Phi\biggl(
            -\frac{\mu_l(\vecx)}{\sigma_l(\vecx)}
        \biggr),
    \end{aligned}
\end{equation}
where the second term is the log probability of feasibility with the posterior mean $\mu_l(\vecx)$ and variance $\sigma_l^2(\vecx)$ of the $l$-th constraint GP fit to $\{(\vecc_n)_l\}_{n=1}^N$.
Note that we use the optimal \emph{feasible} observations $f^{\min}_\Omega \coloneqq \min \{y_n \in Y_N \mid \vecc_n \preceq \veczero_L\}$ and $Y_{N, \Omega} \coloneqq \{\vecy_n \in Y_N \mid \vecc_n \preceq \veczero_L\}$.
When the feasible observation set is empty, we simply drop the \texttt{LogEI}/\texttt{LogEHVI} part following \cite{gardner2014bayesian}.

\paragraph{$q$-batch optimization (\texttt{qLogEI}, \texttt{qLogEHVI}, \texttt{qLogCEI}, \texttt{qLogCEHVI}).}
$q$-batch AFs are selected when $Q-1$ running trials exist in a distributed/asynchronous setup, and let the new candidate $\vecx^{(Q)}$ account for them.
The utilities become the joint improvement of the batch:
\begin{equation}
    \begin{aligned}
        \texttt{qLogEI}&: u^{\texttt{qEI}}(\vecf^{(1:Q)}; f^{\min}) = \max_{q \in [Q]} u^{\texttt{EI}}(f^{(q)}; f^{\min}) = \max_{q \in [Q]} \relu(f^{\min} - f^{(q)}),\\
        \texttt{qLogEHVI}&: u^{\texttt{qEHVI}}(\vecf^{(1:Q)}; Y_N, \vecr) = V(Y_N^{(1:Q)}, \vecr) - V(Y_N, \vecr),
    \end{aligned}
\end{equation}
where $[Q] \coloneqq \{1,\dots,Q\}$ and $Y_N^{(1:q^\prime)} = Y_N \cup \{\vecf^{(q)}\}_{q \in [q^\prime]}$ for $q^\prime \in [Q]$ is the observed objective set augmented with a fantasy sample of the running trials.
The candidate utilities are then computed as follows:
\begin{equation}
    \begin{aligned}
        \Delta u^{\texttt{qEI}}(f^{(Q)} | \vecf^{(1:Q - 1)};f^{\min})
        &= \relu\left(\min\left\{f^{\min},\min_{q \in [Q- 1]} f^{{(q)}}\right\} - f^{(Q)}\right), \\
        \Delta u^{\texttt{qEHVI}}(\vecf^{(Q)} | \vecf^{(1:Q - 1)};Y_N, \vecr)
        &= u^{\texttt{EHVI}}(\vecf^{(Q)};Y_N^{(1:Q-1)}, \vecr).
    \end{aligned}
    \label{eq:qehvi-speedup}
\end{equation}
This computation avoids the exponential complexity of the inclusion-exclusion principle by caching per-fantasy box decompositions~\citep{daulton2021parallel}.
The constrained variants weight each $\vecf^{(q)}$ by its feasibility indicator $\mathbb{I}^{(q)} \coloneqq \mathbb{I}[\vecg^{(q)} \preceq \veczero_L]$:
\begin{equation}
    \begin{aligned}
        \texttt{qLogCEI}&: u^{\texttt{qCEI}}(\vecf^{(1:Q)}, \vecg^{(1:Q)}; f^{\min}_{\Omega})
        = \max_{q \in [Q]} u^{\texttt{EI}}(f^{(q)}; f^{\min}_{\Omega}) \, \mathbb{I}^{(q)}\\
        \texttt{qLogCEHVI}&: u^{\texttt{qCEHVI}}(\vecf^{(1:Q)}, \vecg^{(1:Q)}; Y_{N,\Omega}, \vecr)
        = V\bigl(Y_{N,\Omega}^{(1:Q)}, \vecr\bigr) - V(Y_{N,\Omega}, \vecr),
    \end{aligned}
    \label{eq:qcehvi}
\end{equation}
where $\vecg^{(1:Q)} \coloneqq [\vecg(\vecx^{(1)}), \dots, \vecg(\vecx^{(Q)})]^\top \in \mathbb{R}^{Q \times L}$, and $Y_{N,\Omega}^{(1:q^\prime)} \coloneqq Y_{N, \Omega} \cup \{f^{(q)} \mid \mathbb{I}[\vecg^{(q)} \preceq \veczero_L] = 1, q \in [q^\prime]\}$.
Following \Cref{eq:qehvi-speedup}, the candidate utilities are:
\begin{equation}
    \begin{aligned}
        \Delta u^{\texttt{qCEI}}(\vecf^{(Q)}, \vecg^{(Q)}| \vecf^{(1:Q-1)}, \vecg^{(1:Q-1)}; f^{\min}_{\Omega})
        &= \mathbb{I}^{(Q)} \relu\left(\min\left\{f^{\min}_{\Omega},\min_{q\in [Q-1]}f_{\Omega}^{(q)}\right\} - f^{(Q)}\right), \\
        \Delta u^{\texttt{qCEHVI}}(\vecf^{(Q)}, \vecg^{(Q)} | \vecf^{(1:Q-1)}, \vecg^{(1:Q-1)}; Y_{N,\Omega}, \vecr) &= \mathbb{I}^{(Q)} \, u^{\texttt{EHVI}}(\vecf^{(Q)}; Y_{N,\Omega}^{(1:Q-1)}, \vecr),
    \end{aligned}
\end{equation}
where $f^{(q)}_{\Omega} \coloneqq f^{(q)}$ if $\mathbb{I}^{(q)} = 1$ and $f^{(q)}_{\Omega} \coloneqq +\infty$ otherwise.

Since the outcomes of the running trials are unobserved, \Cref{eq:q-af-eq} draws a fantasy sample $\tilde{\vecf}_s$ and $\tilde{\vecg}_s$ from the joint posterior over the $Q$ points.
The joint sampling allows the new point to consider the correlations among the unobserved points.
Replacing $\mathbb{I}^{(q)}$ with a sigmoid function $w_s^{(q)} \coloneqq \prod_{l=1}^{L}1 / (1 + \exp((\tilde{\vecg}_s^{(q)})_l / \tau))$ of the $s$-th fantasy sample $\tilde{\vecg}_s^{(q)}$ for differentiability, the AFs can be computed as follows:
\begin{equation}
    \begin{aligned}
        \texttt{qLogCEI}(\vecx | \vecx^{(1:Q-1)}; f^{\min}_{\Omega}) &=  \log \frac{1}{S} \sum_{s=1}^{S}
        w_s^{(Q)}\, u^{\texttt{EI}}(\tilde{f}_s^{(Q)}; \tilde{f}^{\min}_{\Omega,s}), \\
        \texttt{qLogCEHVI}(\vecx | \vecx^{(1:Q-1)}; Y_{N,\Omega}, \vecr) &= \log \frac{1}{S} \sum_{s=1}^{S} w_s^{(Q)} u^{\texttt{EHVI}}(\tilde{\vecf}_s^{(Q)}; \tilde{Y}_{N,\Omega,s}^{(1:Q-1)}, \vecr).
    \end{aligned}
    \label{eq:q-af-eq}
\end{equation}
where \smashsmall{$\tilde{\vecf}^{(1:Q)}_s\sim \vecf^{(1:Q)} | Y_N, \tilde{\vecg}^{(1:Q)}_s\sim \vecg^{(1:Q)} | \{\vecc_n\}_{n=1}^N$} is the $s$-th fantasy sample, and we denote \smashsmall{$\tilde{Y}_{N,\Omega,s}^{(1:q^\prime)}\coloneqq Y_{N, \Omega}\cup \{\tilde{\vecf}_s^{(q)} \mid \tilde{\vecg}^{(q)}_s \preceq \veczero_L, q \in [q^\prime]\}$} as the feasible objective set augmented with the $s$-th feasible fantasy sample. Similarly, $\tilde{f}^{\min}_{\Omega,s} \coloneqq \min\left(\{f^{\min}_{\Omega}\} \cup \{\tilde{f}_s^{(q)} \mid \tilde{\vecg}^{(q)}_s \preceq \veczero_L, q \in [Q-1]\}\right)$ is the best objective value augmented with the $s$-th feasible fantasy sample.
Optuna 5.0 uses $u^{\texttt{qEI}}$ and $u^{\texttt{qCEI}}$ but we are migrating them to $\Delta u^{\texttt{qEI}}$ and $\Delta u^{\texttt{qCEI}}$ in Optuna 5.2.
As noted in \Cref{eq:q-batch-acqf-basic}, we speed up the joint posterior sampling via the conditional GP regression.
Although the closed form for $q$EI exists~\citep{chevalier2013fast}, we stick to the QMC estimate to avoid the $Q$-dimensional Gaussian CDF computation and code complexity.

\begin{figure}[t]
  \centering
  \includegraphics[width=0.94\linewidth]{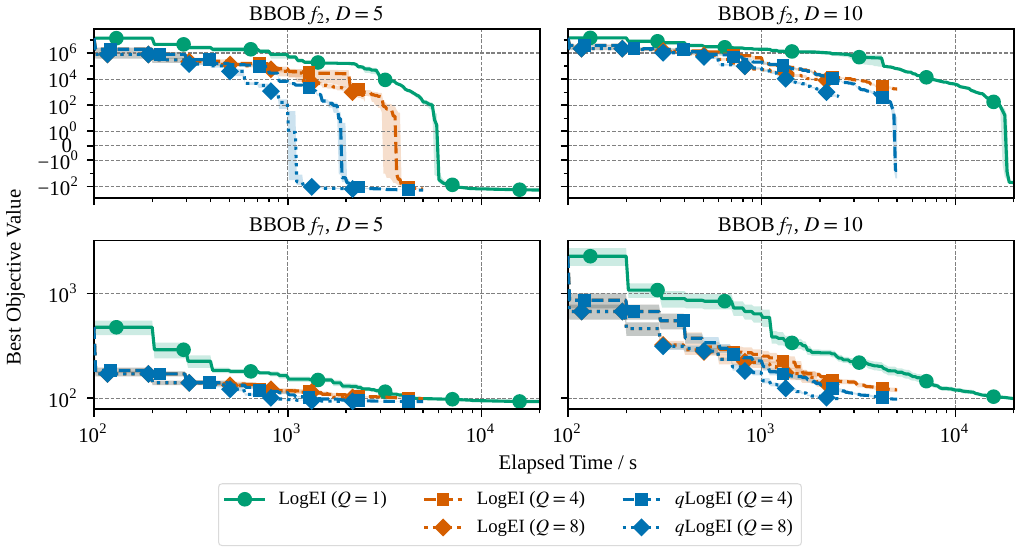}
  \caption{
    Best objective value over simulated elapsed time for \texttt{LogEI} and \texttt{qLogEI} with $Q \in \{4, 8\}$ workers on $f_2$ and $f_7$ of \texttt{bbob}, with serial \texttt{LogEI} ($Q=1$) as a baseline.
    The simulation uses $100$ seconds per evaluation and includes measured suggestion times.
    The curves and shaded areas show the mean and standard error over $10$ random seeds.
    \texttt{qLogEI} significantly outperforms \texttt{LogEI} with the same $Q$ on many of the $24$ functions (see the main text for details).
  }
  \label{fig:q-concat}
\end{figure}

We ran a simple benchmarking of \texttt{qLogEI} against \texttt{LogEI} with $Q\in \{4,8\}$ and $N=200$ over $10$ random seeds on $24$ functions of \href{https://hub.optuna.org/benchmarks/bbob/}{\texttt{bbob}}.
The significance was measured by the Wilcoxon signed-rank test on each pair at $5\%$ for $N=100$ and $N=200$.
To simulate the asynchronous optimization, we used the simulator proposed by \citet{watanabe2023async,watanabe2024fast}.
For $Q=4$, \texttt{qLogEI} significantly outperformed on function IDs of $2$ and $7$ at both $N$, plus $4,8,14,17$ by $N=200$, while \texttt{LogEI} did so on ID of $13$ at both $N$ and of $24$ at $N=200$, $D=5$.
For $Q=8$, \texttt{qLogEI} significantly outperformed on IDs of $2,6,7$ at both $N$, and on $8, 10, 14, 15, 17, 18$ by $N=200$, whereas \texttt{LogEI} never significantly outperformed.
\Cref{fig:q-concat} visualizes the results on $f_2$ and $f_7$.

\subsection{Acquisition function optimization}

\paragraph{Reparameterization trick.}
\label{appx:sec:reparametrization-trick}
Directly sampling $\tilde{\vecf}_s \sim \calN(\vecmu(\vecx), \matSigma(\vecx))$ prevents L-BFGS-B from optimizing stably because the gradients become stochastic.
The following reparameterization trick~\citep{rezende2014stochastic,wilson2017reparameterization,daulton2020differentiable} resolves this issue:
\begin{equation}
    \tilde{\vecf}_s = \vecmu(\vecx) + L(\vecx) \tilde{\boldsymbol{\epsilon}}_s, \quad \tilde{\boldsymbol{\epsilon}}_s \sim \calN(\veczero_M, I_M),
\end{equation}
where $L(\vecx)$ is the Cholesky factor of $\matSigma(\vecx) = L(\vecx) (L(\vecx))^\top$.
Since $\tilde{\boldsymbol{\epsilon}}_s$ does not depend on $\vecx$, the AF in \Cref{eq:af-eq} becomes differentiable with respect to $\vecx$ through $\vecmu$ and $L$ alone.
$\tilde{\boldsymbol{\epsilon}}_s$ only needs to stay fixed within a single AF optimization and can be freshly re-sampled at each trial.
Note that our pipeline employs the independence assumption, making $\matSigma(\vecx)=\mathrm{diag}[(\sigma_1(\vecx))^2, \dots, (\sigma_M(\vecx))^2]$ and $L(\vecx) = \mathrm{diag}[\sigma_1(\vecx), \dots, \sigma_M(\vecx)]$.
The same trick applies to the $q$-batch AFs such as \texttt{qLogEI}, where the fantasy samples $\tilde{\vecf}_s^{(1:Q-1)}$ in \Cref{appx:sec:gp-basics} must be drawn jointly from $\calN(\vecmu^{(1:Q-1)}, \matSigma^{(1:Q-1)})$:
\begin{equation}
    \tilde{\vecf}_s^{(1:Q-1)} = \vecmu^{(1:Q-1)} + L^{(1:Q-1)} \tilde{\boldsymbol{\epsilon}}_s, \quad \tilde{\boldsymbol{\epsilon}}_s \sim \calN(\veczero_{Q-1}, I_{Q-1}),
\end{equation}
where $L^{(1:Q-1)}$ is the Cholesky factor of $\matSigma^{(1:Q-1)}$.
In contrast to the diagonal case above, the full Cholesky factor preserves the correlations among the $Q-1$ running points, and fixing $\tilde{\boldsymbol{\epsilon}}_s$ again renders the QMC estimates of the $q$-batch AFs deterministic and differentiable.

\paragraph{Limitations of optimization for discrete dimensions.}
As we have no access to gradients in discrete dimensions, combinatorial problems need to be solved to optimize AFs.
The most well-known approach used by GPyOpt~\citep{gpyopt2016} optimizes AFs in continuous space and rounds to the closest grid points in a posthoc manner. 
A fundamental issue with this approach is that the exploratory nature of EI-based AFs drives them to evaluate intermediate points.
However, in a discrete space, these points simply do not exist. 
Therefore, the strategy of optimizing in a continuous space and then rounding is inherently unsuitable.
\citet{daulton2022bayesian} tackle this issue by relaxing the problem to optimize discrete distribution parameters, but this approach requires computing the expectation of costly AFs and often suffers from a discretization gap between the optimized continuous parameters and the final derived discrete parameters.
To this end, we adopted the heuristic used by BoTorch.

\subsection{Pitfalls encountered during development}

This section lists the practical issues we encountered while implementing the pipeline in \Cref{sec:design-choices}.

\paragraph{Numerical instability.}
\begin{itemize}
    \item \emph{Double precision.}
    Kernel matrices are often nearly singular, e.g., when two observations are close to each other or the length scales are large, so we use double precision.
    Note that PyTorch uses 32 bit by default, which is a pitfall.
    \item \emph{Cholesky factorization.}
    We compute the Cholesky factor $L_C$ of $C_N = L_C L_C^\top$ once and solve all the linear systems by two triangular solves instead of the inverse.
    This is both faster and more stable than \texttt{numpy.linalg.inv} (see \href{https://github.com/optuna/optuna/issues/6230}{Issue\#6230} and \href{https://github.com/optuna/optuna/pull/6296}{PR\#6296}).
    \item \emph{Posterior variance.}
    The posterior variance may become slightly negative due to cancellation errors in $\varf - k_\star^\top C_N^{-1} k_\star$, so we clamp it at zero.
    Since the gradient of the standard deviation diverges at zero variance, AFs add a small jitter of $10^{-12}$ to the variance before taking its square root.
    \item \emph{Noise variance.}
    Without a lower bound, the MAP estimation can drive $\varn$ to zero and make $C_N$ singular.
    We thus enforce $\varn \geq 10^{-6}$ via the log-transformation of $\varn - 10^{-6}$ and fix $\varn$ at this bound for deterministic objectives.
\end{itemize}

\paragraph{Minor details for runtime optimization.}
\begin{itemize}
    \item \emph{Caching.}
    We cache the kernel hyperparameters from the previous trial, the Cholesky factor, and the pairwise squared differences (\href{https://github.com/optuna/optuna/pull/6244}{PR\#6244}).
    \item \emph{Thread limiting.}
    The thread pools of OpenMP and OpenBLAS compete for the same cores on Linux, so limiting the number of threads was effective (see \href{https://github.com/optuna/optuna/pull/6191}{PR\#6191}, \href{https://github.com/optuna/optuna/pull/6753}{PR\#6753}, \href{https://github.com/optuna/optuna/issues/6768}{Issue\#6768}, and \href{https://github.com/scipy/scipy/issues/22438}{SciPy Issue~\#22438}).
    \item \emph{Tensor operations.}
    We profiled the tensor operations and picked the fast ones (\href{https://github.com/optuna/optuna/pull/6248}{PR\#6248}, \href{https://github.com/optuna/optuna/pull/6257}{PR\#6257}, \href{https://github.com/optuna/optuna/pull/6300}{PR\#6300}).
    We also use in-place operators where possible.
\end{itemize}

\section{Experimental setup details}
\label{appx:sec:experiment-setup}

\paragraph{Software environment.}
The experiment scripts target Python 3.13.
\Cref{tab:benchmark-software} lists the installed versions in the environment used to regenerate the benchmark figures, with dependencies pinned by the experiment repository's \texttt{uv.lock}.

\begin{table}[t]
  \caption{Software versions in the environment used to regenerate the benchmark figures.}
  \label{tab:benchmark-software}
  \centering
  \begin{tabular}{ll}
    \toprule
    Software & Version \\
    \midrule
    Python & 3.13.16 \\
    NumPy & 2.5.0 \\
    SciPy & 1.18.0 \\
    PyTorch & \texttt{2.12.1+cpu} \\
    Optuna & 5.0.0 \\
    Optuna Integration & 5.0.0 \\
    BoTorch & 0.18.1 \\
    GPyTorch & 1.15.2 \\
    OptunaHub & 0.5.0 \\
    \texttt{coco-experiment} & 2.8.2 \\
    \texttt{optproblems} & 1.3 \\
    \texttt{diversipy} & 0.9 \\
    Matplotlib & 3.11.0 \\
    \bottomrule
  \end{tabular}
\end{table}

\paragraph{Runtime hardware.}
For the serial runtime benchmarks, we use an x86-64 laptop with an Intel Core Ultra 7 155H processor (16 physical cores and 22 hardware threads) and $15.1$\,GiB of system memory visible to the operating system.
The laptop runs Arch Linux, and all samplers execute on the CPU.

\paragraph{Benchmark configuration.}
We load BBOB, constrained BBOB (CBBOB), and WFG from the OptunaHub registry at revision \texttt{9c08e2f981260bfe24fbce7d7ee9714c4bd482ea}.
For the optimization-performance benchmarks, we use random seeds $42$--$46$ for \texttt{BoTorchSampler} and $42$--$61$ for the other samplers.
For the serial runtime benchmarks, all samplers use random seeds $42$--$46$.
For the WFG average ranks, we compute hypervolume with reference point $(3,5,\ldots,2M+1)$ for $M$ objectives.

\paragraph{Note on reference runtimes.}
Since concurrency does not affect the performance metric used in \Cref{fig:average-rank}, studies were run concurrently to complete the full suite (all problems in BBOB, CBBOB, and WFG) efficiently.
The full-suite runtimes reported in \Cref{sec:results-and-discussion} are provided for reference only due to the following factors:
\begin{enumerate}
  \item Resource usage varies by problem; for example, WFG ($M{=}3$) and CBBOB with many constraints are much more CPU-intensive.
  \item \texttt{BoTorchSampler} requires significantly more computational resources, so we reduced the number of concurrent studies for it.
  \item The runtime of each study is affected differently depending on the specific combination of problems and samplers running concurrently; for example, although we used the same concurrency level for BBOB and CBBOB, runtimes increase when many CBBOB studies run concurrently.
\end{enumerate}
The last factor may explain why \texttt{GPSampler} took a relatively longer reference runtime on CBBOB.

\section{Track record of core pull requests}
\label{appx:sec:pr-track-record}
This section lists the track record of core pull requests up to Optuna 5.0.

\begin{enumerate}
  \item Native support (v3.6): \href{https://github.com/optuna/optuna/pull/5185}{\#5185},\href{https://github.com/optuna/optuna/pull/5247}{\#5247},\href{https://github.com/optuna/optuna/pull/5274}{\#5274},\href{https://github.com/optuna/optuna/pull/5279}{\#5279}
  \item Constrained optimization (v4.2): \href{https://github.com/optuna/optuna/pull/5715}{\#5715}
  \item Multi-objective optimization (v4.4): \href{https://github.com/optuna/optuna/pull/6039}{\#6039},\href{https://github.com/optuna/optuna/pull/6052}{\#6052},\href{https://github.com/optuna/optuna/pull/6069}{\#6069}
  \item Redesign of internal APIs (v4.5, v4.6): \href{https://github.com/optuna/optuna/pull/6152}{\#6152},\href{https://github.com/optuna/optuna/pull/6153}{\#6153},\href{https://github.com/optuna/optuna/pull/6166}{\#6166},\href{https://github.com/optuna/optuna/pull/6182}{\#6182},\href{https://github.com/optuna/optuna/pull/6197}{\#6197},\href{https://github.com/optuna/optuna/pull/6243}{\#6243}
  \item Constrained multi-objective optimization (v4.5): \href{https://github.com/optuna/optuna/pull/6198}{\#6198},\href{https://github.com/optuna/optuna/pull/6224}{\#6224},\href{https://github.com/optuna/optuna/pull/6235}{\#6235}
  \item Speedup (v4.5, v4.6): \href{https://github.com/optuna/optuna/pull/6191}{\#6191},\href{https://github.com/optuna/optuna/pull/6244}{\#6244},\href{https://github.com/optuna/optuna/pull/6248}{\#6248},\href{https://github.com/optuna/optuna/pull/6257}{\#6257},\href{https://github.com/optuna/optuna/pull/6268}{\#6268},\href{https://github.com/optuna/optuna/pull/6273}{\#6273},\href{https://github.com/optuna/optuna/pull/6274}{\#6274},\href{https://github.com/optuna/optuna/pull/6296}{\#6296},\href{https://github.com/optuna/optuna/pull/6300}{\#6300}
  \item $q$-batch suggestion (v4.8 -- v5.0): \href{https://github.com/optuna/optuna/pull/6430}{\#6430},\href{https://github.com/optuna/optuna/pull/6481}{\#6481},\href{https://github.com/optuna/optuna/pull/6640}{\#6640},\href{https://github.com/optuna/optuna/pull/6721}{\#6721},\href{https://github.com/optuna/optuna/pull/6744}{\#6744},\href{https://github.com/optuna/optuna/pull/6760}{\#6760},\href{https://github.com/optuna/optuna/pull/6779}{\#6779},\href{https://github.com/optuna/optuna/pull/6792}{\#6792}
  \item Stable support in Optuna (v5.0): \href{https://github.com/optuna/optuna/pull/6715}{\#6715}
\end{enumerate}

\section{Updates since Optuna 5.0}
\label{appx:sec:updates-since-optuna-5}
\begin{enumerate}
  \item (Optuna 5.2; \href{https://github.com/optuna/optuna/pull/6983}{\#6983}) Use $\Delta u^{\texttt{qEI}}$ and $\Delta u^{\texttt{qCEI}}$ instead of $u^{\texttt{qEI}}$ and $u^{\texttt{qCEI}}$.
\end{enumerate}

\end{document}